\documentclass[letterpaper, 10 pt, conference]{ieeeconf}  

\IEEEoverridecommandlockouts                              

\usepackage{graphics} 
\usepackage{multirow}
\usepackage{booktabs}
\usepackage{adjustbox}
\usepackage{amsmath}
\usepackage{graphicx}
\usepackage{caption}
\usepackage{tabularx}
\usepackage{array}
\usepackage{xcolor}

\usepackage[normalem]{ulem}
\usepackage[hidelinks]{hyperref}
\hypersetup{
  pdftitle={When Does Tracking Error Matter in UMI? An Empirical Study of Pose Noise and Manipulation Performance},
  pdfauthor={Hong Li, Yue Xu, Yankang Dong, Yujun Shen, Nan Xue, Yong-Lu Li}
}

\title{\LARGE \bf
When Does Tracking Error Matter in UMI? An Empirical Study of Pose Noise and Manipulation Performance
}

\author{%
  \authorblockN{Hong Li$^{1}$, Yue Xu$^{1}$, Yankang Dong$^{1}$,
    Yujun Shen$^{2}$, Nan Xue$^{2}$, Yong-Lu Li$^{1,3,\dagger}$}
  \authorblockA{$^{1}$Shanghai Jiao Tong University\quad
    $^{2}$Ant Group\quad $^{3}$Shanghai Innovation Institute}
  \thanks{$^{\dagger}$Correspondence to: Yong-Lu Li
    $\langle$\href{mailto:yonglu_li@sjtu.edu.cn}{{\fontencoding{T1}\fontfamily{lmtt}\selectfont\detokenize{yonglu_li@sjtu.edu.cn}}}$\rangle$.}%
}

\begin{document}

\IEEEaftertitletext{%
    \vspace*{-12pt}
    \begin{minipage}{\textwidth}
    \centering
    \includegraphics[width=\textwidth]{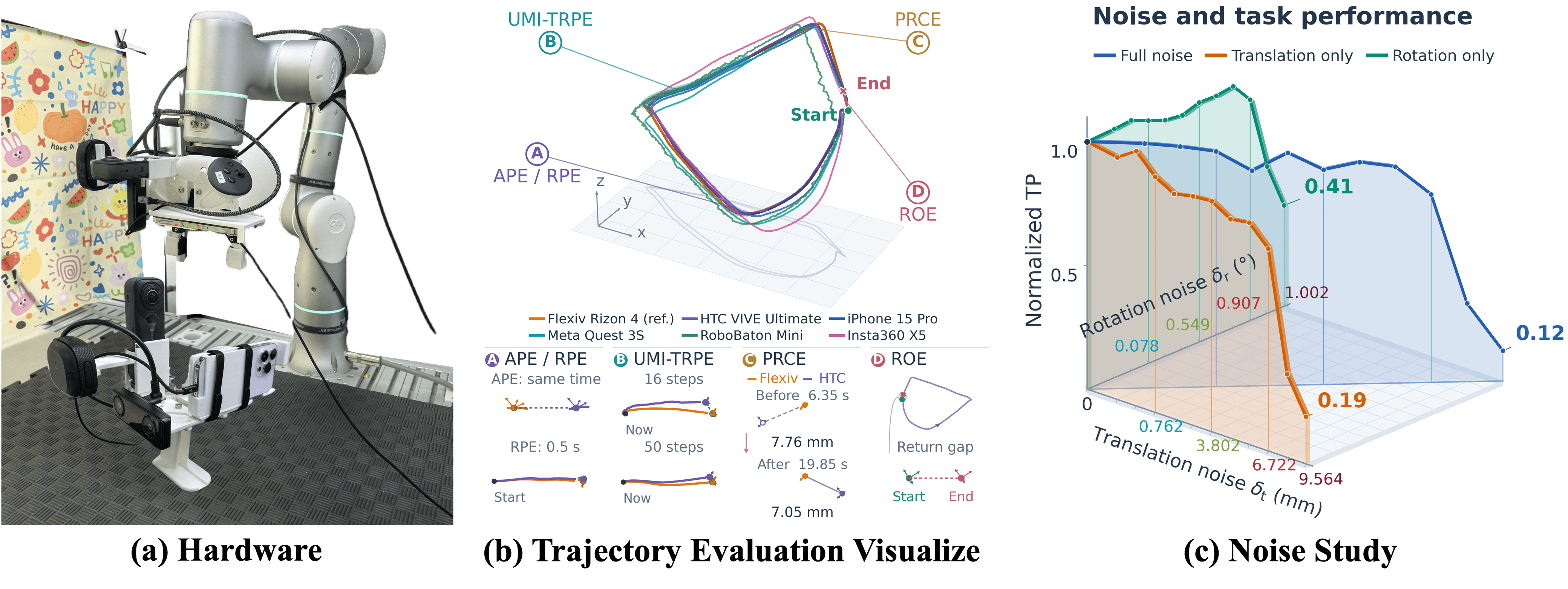}
    \captionof{figure}{Overview of pose-tracker evaluation. We mount pose trackers on a robot end-effector and a handheld device (a), record synchronized trajectories and develop evaluation metrics (b), and study how noise affects task performance (c).}
    \label{fig:teaser}
    \end{minipage}
}
\maketitle
\thispagestyle{empty}
\pagestyle{empty}

\begin{abstract}
Data quality is critical to robot learning, encompassing acquisition quality and scene, object, and trajectory diversity. Previous studies primarily focus on increasing data diversity and selecting informative demonstrations, while intrinsic sensing quality remains less explored, with exceptions such as Robo-Fisheye’s~\cite{xue2026rethinking} investigation of camera selection. In this work, we evaluate pose-tracker errors and their effects on policy learning. To this end, we mount multiple pose trackers in robot-end-effector and handheld configurations to simultaneously record the same motions and develop metrics to evaluate tracking accuracy. Building on this evaluation, we systematically investigate how trajectory noise affects task performance. Extensive experiments reveal three findings: \textbf{(1)} All evaluated trackers exhibit non-negligible error relative to the robot reference, with higher motion speeds increasing tracking errors. The HTC VIVE Ultimate Tracker achieves the highest overall accuracy in our evaluation. \textbf{(2)} Policies are robust within a limited noise range, and mild noise can improve task performance in some cases. Specifically, performance degradation is less than 10\% when relative pose noise is below 4.5~mm in translation and $0.7^\circ$ in rotation, or absolute pose noise is below 17~mm and $3^\circ$, respectively. \textbf{(3)} Incorporating clean teleoperation data with two-stage training strategy can mitigate performance degradation caused by noisy tracjectory.
\end{abstract}

\vspace{1pt}
\noindent\textbf{Project page:}\enspace\url{https://lihongcs.github.io/robopose/}.\par

\section{INTRODUCTION}

With recent advances in robot learning, policy models are trained on increasingly large datasets~\cite{dyna2026dyna2}. Robot demonstrations provide direct supervision for policy learning, but their collection is costly and time-consuming. Universal Manipulation Interface (UMI) data~\cite{chi2024universal} and egocentric human-hand data~\cite{zheng2026egoscale} are therefore widely used for policy pretraining. UMI employs the same end-effector as the target robot, policies trained on UMI data can transfer zero-shot to real-robot. Training exclusively on UMI data has also yielded substantial advances. In contrast, egocentric data generally require further adaptation to the target robot platform.

\begin{table*}[!t]
\centering
\caption{Summary of Pose Trackers Used in UMI Systems.}
\begin{tabular}{@{}lc@{}}
\toprule
\textbf{Pose-Tracking System} & \textbf{Representative Works} \\
\midrule
Visual SLAM & UMI~\cite{chi2024universal}, ForceMimic~\cite{liu2024forcemimic}, FastUMI~\cite{zhaxizhuoma2025fastumi}, ViTaMIn~\cite{liu2025vitamin}, MV-UMI~\cite{rayyan2026mv}, Touch in the Wild~\cite{zhu2026touch},  HiFi-UMI~\cite{ai2026hifi} \\
HTC & AetheRock~\cite{li2026aetherock}, RDT2~\cite{liu2026rdt2},TouchGuide~\cite{zhang2026touchguide},TacUMI~\cite{cheng2026tacumi}, OmniUMI~\cite{luo2026omniumi}, HuMI~\cite{nai2026humanoid} \\
Meta Quest & exUMI~\cite{xu2025exumi}, ActiveUMI~\cite{zeng2025activeumi}, ViTaMIn-B~\cite{li2025vitamin}, YUBI~\cite{ohkawa2026yubi} \\
iPhone & iPhUMI~\cite{patel2026bpp}, Hommi~\cite{xu2026hommi}, Robopocket~\cite{fang132026robopocket}, DexUMI~\cite{xu2025dexumi}, UMI-FT~\cite{choi2026wild} \\
Motion Capture System & FreeTacMan~\cite{wu2025freetacman} \\
\bottomrule
\end{tabular}
\label{tab: pose_tracker_summarise}
\end{table*}

Data quality is crucial for these large-scale models~\cite{belkhale2023data}, including sensor quality and diversity in scenes, objects~\cite{lin2025data}, and trajectories~\cite{hejna2025robot}. As UMI data closely resemble robot data, they are widely used to train robotic models, including Vision-Language-Action (VLA)~\cite{intelligence2025pi} models and World-Action Models (WAMs)~\cite{kim2026cosmos}. UMI systems use different modules for data collection, including pose trackers for end-effector trajectories, cameras for fisheye observations, and modules for gripper-width measurements. Robo-Fisheye~\cite{xue2026rethinking} investigates the selection of fisheye cameras for robot learning. However, the role of pose trackers has not been comprehensively investigated in previous work.

To comprehensively study the utility of pose trackers, we address three key questions: (1) Can any pose tracker match the robot-reference trajectory with negligible error, and what tracking accuracy is sufficient for robot policy learning? (2) Is task success rate linearly related to trajectory accuracy? (3) How can the effects of noisy trajectory data be mitigated?

To address the above questions, our study consists of two aspects: \textbf{pose-tracker trajectory evaluation} and analysis of \textbf{pose-noise effects on policy learning}. First, we mount multiple commonly adopted pose trackers on a robot-EEF and a handheld device to simultaneously record the same motion trajectories and develop metrics to quantify their differences across four dimensions. Data acquisition is evaluated using valid frame rate (\textbf{FPS}) and acquisition-to-transmission latency (\textbf{Latency}); trajectory consistency measures return-to-origin error (\textbf{ROE}) and the stability of relative poses among trackers using Pairwise Rigid Consistency Error (\textbf{PRCE}); and trajectory accuracy measures Absolute Pose Error (\textbf{APE}) and Relative Pose Error (\textbf{RPE}) against a reference; UMI Trajectory-Relative Pose Error (\textbf{UMI-TRPE}) quantifies relative pose errors over UMI policy prediction horizons.

Based on the evaluated trajectories, we identify \textbf{absolute pose error} and \textbf{frame-to-frame relative pose error} distributions relative to Flexiv trajectories for the robot-EEF and Holistic Fusion~\cite{nubert2026holistic} pseudo-reference trajectories for the handheld. We then collect real-robot teleoperation and RoboTwin~\cite{mu2025robotwin} simulation demonstrations as high-quality action data, while using UMI demonstrations as practical noisy data. We use exUMI~\cite{xu2025exumi} with Meta Quest 3S for UMI data collection and the Flexiv Rizon 4 for teleoperation and policy inference. We sample absolute pose noise and relative pose noise at varying scales and inject it into the demonstrations to investigate how noise affects task performance. To mitigate noise-induced performance degradation, we further investigate mixed and two-stage training with clean data, simulating the combination of noisy UMI and clean teleoperation demonstrations.

Our extensive study reveals three key findings: \textbf{1.} All evaluated pose trackers exhibit non-negligible errors relative to the robot, with higher motion speeds increasing tracking errors. The HTC VIVE Ultimate Tracker achieves the highest overall accuracy in our evaluation. \textbf{2.} Task performance remains robust within a limited noise range but declines sharply beyond a certain threshold. Degradation is mild when relative pose noise is below 4.5~mm in translation and $0.7^\circ$ in rotation, or absolute pose noise is below 17~mm and $3^\circ$, respectively; mild noise can even improve performance in some cases. \textbf{3.} Incorporating clean data, such as teleoperation demonstrations in practice, mitigates noise-induced performance degradation, with two-stage training yielding greater gains than mixed training at high noise levels.

\section{Related Work}

\textbf{Robot Data Collection System.} 
Universal Manipulation Interface (UMI) and egocentric data are widely used to train robot policies. By using the same end-effector as the target robot, UMI enables zero-shot transfer to real robots. UMI~\cite{chi2024universal} collects wrist-mounted fisheye observations, gripper widths, and pose trajectories. exUMI~\cite{xu2025exumi}, AetheRock~\cite{li2026aetherock}, TouchGuide~\cite{zhang2026touchguide}, TacUMI~\cite{cheng2026tacumi}, and OmniUMI~\cite{luo2026omniumi} extend these observations with tactile and force sensing. Egocentric methods, including EgoMimic~\cite{kareer2025egomimic}, EgoDex~\cite{hoque2026egodex}, and EgoScale~\cite{zheng2026egoscale}, collect first-person visual observations together with wrist motion and 3D hand or finger trajectories. These data are widely used to pretrain robot policies and transfer human manipulation skills to dexterous hands.

\textbf{Pose Tracker in UMI.} Pose trackers record tool center point trajectories for learning relative-pose actions. Table~\ref{tab: pose_tracker_summarise} summarizes the tracking systems adopted by existing methods. UMI~\cite{chi2024universal}, ForceMimic~\cite{liu2024forcemimic}, FastUMI~\cite{zhaxizhuoma2025fastumi}, ViTaMIn~\cite{liu2025vitamin}, and MV-UMI~\cite{rayyan2026mv} use visual SLAM based on Stella VSLAM or customized variants. AetheRock~\cite{li2026aetherock}, RDT2~\cite{liu2026rdt2}, TouchGuide~\cite{zhang2026touchguide}, TacUMI~\cite{cheng2026tacumi}, OmniUMI~\cite{luo2026omniumi}, and HuMI~\cite{nai2026humanoid} use HTC VIVE trackers. exUMI~\cite{xu2025exumi} and ActiveUMI~\cite{zeng2025activeumi} use Meta Quest controllers, enabling simultaneous recording of bimanual and headset trajectories. iPhUMI~\cite{patel2026bpp}, Hommi~\cite{xu2026hommi}, RoboPocket~\cite{fang132026robopocket}, and DexUMI~\cite{xu2025dexumi} use iPhones for their connectivity, edge computing, and visualization capabilities. FreeTacMan~\cite{wu2025freetacman} uses high-precision motion capture, but its cost and infrastructure requirements limit in-the-wild collection.

\textbf{Demonstration Quality in Imitation Learning.} Data quality depends on sensing fidelity and demonstration characteristics. Belkhale et al.~\cite{belkhale2023data} characterize data quality through action divergence and transition diversity, showing that state diversity is not always beneficial. RoboMimic~\cite{robomimic2021} studies demonstration quality and observation choices, emphasizing wrist-camera inputs and image augmentation. Lin et al.~\cite{lin2025data} show that environment and object diversity improve generalization more effectively than additional demonstrations under fixed conditions. Robo-Fisheye~\cite{xue2026rethinking} examines how camera properties affect localization and generalization. In contrast, we investigate how pose-tracker errors affect UMI trajectory quality and policy learning.

\section{Pose Trajectory Study}

In this section, we present the hardware configuration for trajectory collection (Sec.~\ref{subsec: hardware}), introduce the pose metrics (Sec.~\ref{subsec: pose_metric}), and describe the pose-tracker study framework (Sec.~\ref{subsec: study_framework}) and experimental setup (Sec.~\ref{subsec: exp-setup}).
    
\subsection{Hardware Configuration}
\label{subsec: hardware}

Robots provide high position-control accuracy, which pose trackers in UMI to pursuit. In contrast, handheld UMI devices support faster motion and a larger workspace than robot. To capture both conditions, we collect trajectory data using two hardware configurations, as shown in Fig.~\ref{fig:teaser}(a). The first mounts the trackers on a robot-EEF, allowing their trajectories to be evaluated against a real-robot. The second mounts the same tracker assembly on a handheld device, enabling faster motion and a larger workspace that more closely resemble UMI data collection. Both configurations use the same mechanical arrangement, with all sensors oriented parallel or perpendicular to the reference axes to facilitate cross-tracker coordinate alignment. We mainly evaluate the Meta Quest 3s, HTC VIVE Ultimate Tracker, RoboBaton Mini, iPhone 15 Pro, and Insta360 X5.

\subsection{Pose Tracker Metrics}
\label{subsec: pose_metric}

Tracker trajectories serve as actions in UMI data, and their utility depends on data acquisition utility, trajectory accuracy and downstream policy learning. Accordingly, we formulate the Pose Tracker Metrics along the following dimensions:

\textbf{Data Acquisition.} We evaluate valid frame rate (\textbf{FPS}) and acquisition-to-transmission latency (\textbf{Latency}), which affect data usability and trajectory error.

\textbf{Trajectory Accuracy.} To evaluate overall accuracy, we adopt the standard evo toolkit~\cite{grupp2017evo}, which has been widely used in SLAM studies~\cite{teed2021droid}. We report both \textit{Absolute Pose Error (\textbf{APE})} and \textit{Relative Pose Error (\textbf{RPE})}. APE compares the estimated and reference in a common coordinate frame over the entire sequence, measuring global consistency and accumulated drift. In contrast, RPE evaluates relative pose errors over fixed time intervals, reflecting local motion accuracy and short-term drift. We use an interval of 0.5~s.

\textbf{Trajectory Consistency.} We evaluate tracker consistency from two perspectives: return-to-origin accuracy and inter-tracker stability during motion. We propose the \textit{Return-to-Origin Error} (\textbf{ROE}) to measure the deviation from the initial pose after returning to the origin, which reflects the tracker's mapping quality. We further propose the \textit{Pairwise Rigid Consistency Error} (\textbf{PRCE}) to measure variations in the relative poses among trackers during motion. This consistency is critical for UMI because transforming tracker poses into the end-effector tool center point (TCP) frame relies on a fixed mechanical transform between the tracker and TCP.

Specifically, let $\mathcal{S}=\{1,\ldots,K\}$ denote the set of $K$ pose trackers, and let $\mathbf{T}_i(t)\in\mathrm{SE}(3)$ denote the pose of tracker $i\in\mathcal{S}$ at frame $t$ in a common reference frame. Let $s$ and $e$ denote the start and end frame indices of a return-to-origin trajectory, with tracker poses $\mathbf{T}_i(s)$ and $\mathbf{T}_i(e)$, respectively. The ROE is defined as
\begin{equation}
\mathbf{E}_i^{\mathrm{ROE}}
=
\mathbf{T}_i(s)^{-1}\mathbf{T}_i(e).
\label{eq:roe}
\end{equation}
An exact return to the initial pose yields $\mathbf{E}_i^{\mathrm{ROE}}=\mathbf{I}_4$.

For two trackers $i,j\in\mathcal{S}$ rigidly mounted on the same body, their relative pose at frame $p$ is $\mathbf{T}_{ij}(p)=\mathbf{T}_i(p)^{-1}\mathbf{T}_j(p)$, and their relative pose at frame $q$ is $\mathbf{T}_{ij}(q)=\mathbf{T}_i(q)^{-1}\mathbf{T}_j(q)$. The PRCE is then defined as
\begin{equation}
\mathbf{E}_{ij}^{\mathrm{PRCE}}(p,q)
=
\mathbf{T}_{ij}(p)^{-1}\mathbf{T}_{ij}(q).
\label{eq:prce}
\end{equation}
If the relative pose between the two trackers remains unchanged, $\mathbf{E}_{ij}^{\mathrm{PRCE}}(p,q)=\mathbf{I}_4$.

\textbf{UMI Trajectory-Relative Pose Error.}
To quantify tracking errors in the relative-action representation used by UMI policies, we evaluate relative pose error over policy prediction horizons, denoted as \textit{UMI Trajectory-Relative Pose Error (\textbf{UMI-TRPE})}. Let $\mathcal{O}_{t-m+1:t}$ denote the $m$-frame observation chunk ending at frame $t$. Following UMI~\cite{chi2024universal}, the policy takes the corresponding observations and end-effector states as input and predicts the next $n$ action poses at frames $t+1,\ldots,t+n$. All states and actions are expressed relative to the last observed pose:
\begin{equation}
\widetilde{\mathbf{T}}_i(\tau \mid t)
=
\mathbf{T}_i(t)^{-1}\mathbf{T}_i(\tau),
\qquad
\tau\in\{t-m+1,\ldots,t+n\}.
\label{eq:umi_relative_pose}
\end{equation}
Given tracker $i$ and reference trajectory $r$, UMI-TRPE at prediction horizon $h\in\{1,\ldots,n\}$, measured in future steps from frame $t$, is computed as
\begin{equation}
\mathbf{E}_i^{\mathrm{UMI\text{-}TRPE}}(t,h)
=
\widetilde{\mathbf{T}}_r(t+h\mid t)^{-1}
\widetilde{\mathbf{T}}_i(t+h\mid t).
\label{eq:umi_trpe}
\end{equation}
The translational and rotational components of $\mathbf{E}_i^{\mathrm{UMI\text{-}TRPE}}(t,h)$ quantify trajectory disagreement in the relative-pose representation used by UMI policies. In our study, we evaluate $h=16$ and $h=50$, corresponding to endpoints $t+16$ and $t+50$, respectively.

\begin{figure*}[!t]
    \centering
    \includegraphics[width=1.0\linewidth]{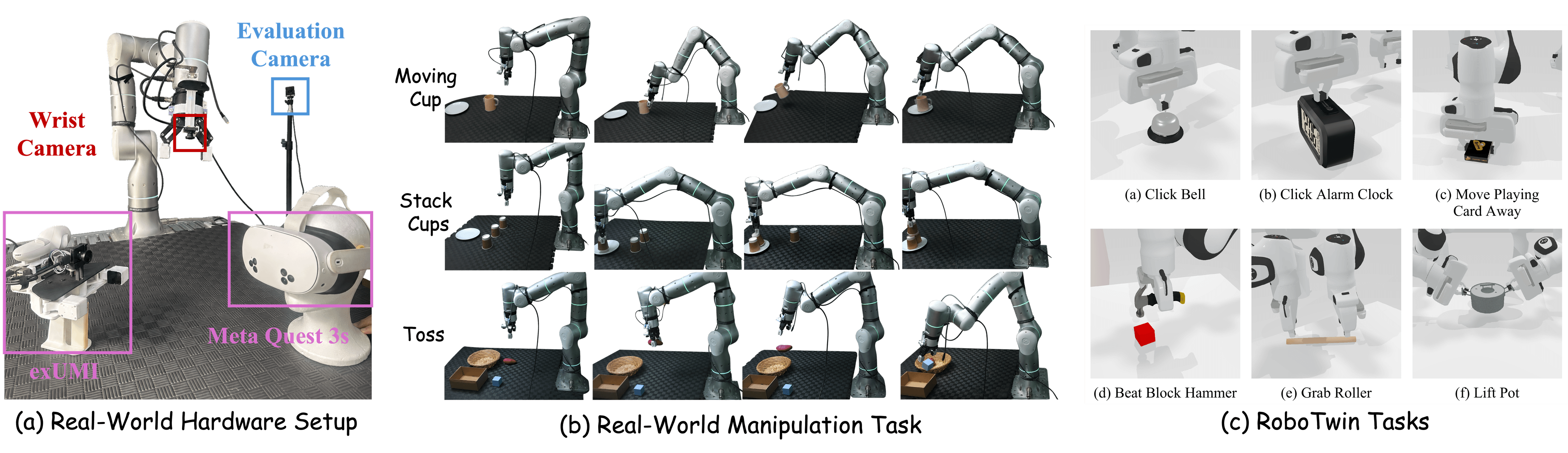}
    \caption{Real-World Setup and real-world and RoboTwin~\cite{mu2025robotwin} Tasks.}
    \label{fig:realworld-setting-and-task}
\end{figure*}

\subsection{Pose Tracker Study Framework}
\label{subsec: study_framework}
We then present the pose-tracker study framework, including the research questions, noise-distribution modeling, and the noise evaluation setup.

\textbf{Study Question.} Our study investigates the pattern between pose-tracker noise and robotic task performance. Pose trackers exhibit errors relative to robot-arm trajectories, but whether these errors translate linearly into performance degradation remains unclear. We therefore address the following questions: \textbf{(1)} Does an \textbf{oracle tracker} exist whose demonstrations yield the same task performance as robot data? \textbf{(2)} Does \textbf{high-speed} UMI data collection introduce greater trajectory noise? \textbf{(3)} Is pose-tracker noise \textbf{linearly related} to task performance? \textbf{(4)} Does task performance follow the same trend across \textbf{noise configurations}? \textbf{(5)} What \textbf{solutions} can mitigate performance degradation caused by noisy trajectories?

\textbf{Study Methods.} To address \textbf{Questions (1) and (3)}, we introduce \textbf{Absolute Pose Error Modeling}, which fits tracker-specific distributions to absolute pose errors relative to the reference trajectory. \textbf{Frame-to-Frame Relative Pose Error Modeling} identifies frame-to-frame relative pose error distributions from temporally paired tracker and reference motions. We then introduce \textbf{Noise Sampling and Injection}, which samples from these distributions and perturbs demonstration trajectories at varying scales, jointly or separately perturbing translation and rotation. We train policies on the perturbed trajectories to evaluate how noise affects task performance. To address \textbf{Question (2)}, we analyze robot-EEF and handheld trajectories to assess how motion speed affect tracking errors. Following Holistic Fusion~\cite{nubert2026holistic}, we adapt its offline fusion framework to handheld evaluation by transferring calibration parameters estimated from Robot-EEF trajectories, enabling pseudo-reference trajectory estimation without a robot reference. For \textbf{Question (4)}, we compare performance trends across simulation, UMI, and teleoperation demonstrations under absolute pose noise and relative pose noise. For \textbf{Question (5)}, we combine clean and noisy demonstrations through mixed and two-stage training to test whether high-quality action data can recover performance degraded by trajectory noise.

\textbf{Data Collection.} To support our experimental analysis, we collect \textbf{trajectory-comparison data} and \textbf{demonstration data}. First, we use robot-EEF and handheld configurations to simultaneously record the same motions with all trackers, collecting 100 episodes per setup. We then use exUMI with Meta Quest 3S and a teleoperation system to collect 400 UMI demonstrations and 200 teleoperation demonstrations per task for three real-world manipulation tasks: Moving Cup, Stack Cups, and Toss (Fig.~\ref{fig:realworld-setting-and-task}(a,b)). Finally, we collect 200 episodes per task for six RoboTwin~\cite{mu2025robotwin} tasks: Click Bell, Click Alarm Clock, Move Playing Card Away, Beat Block Hammer, Grab Roller, and Lift Pot (Fig.~\ref{fig:realworld-setting-and-task}(c)).

\subsection{Trajectory Reference Construction and Noise Modeling}

\begin{table*}[!t]
    \centering
    \small
    \setlength{\tabcolsep}{3.5pt}
    \renewcommand{\arraystretch}{1.0}
    \caption{Comparison of trackers' trajectories in robot-EEF and handheld configurations, using Flexiv Rizon 4 trajectories as the oracle reference and Holistic Fusion~\cite{nubert2026holistic} trajectories as the pseudo-reference, respectively. The best results are \textbf{bolded}, and the worst are \underline{underlined}.}
    \label{tab:pose-tracker-normal-comparison}

    \resizebox{\textwidth}{!}{\begin{tabular}{l*{8}{c}}
        \toprule
        \multirow{2}{*}{Pose tracker}
        & \multicolumn{2}{c}{Data Acquisition}
        & \multicolumn{2}{c}{Trajectory Accuracy}
        & \multicolumn{2}{c}{UMI-TRPE}
        & \multicolumn{2}{c}{Trajectory Consistency} \\
        \cmidrule(lr){2-3}
        \cmidrule(lr){4-5}
        \cmidrule(lr){6-7}
        \cmidrule(lr){8-9}

        & Valid FPS (Hz)$\uparrow$ & Latency P50/P95 (ms)$\downarrow$ & APE (mm/$^\circ$)$\downarrow$ & $\mathrm{RPE}_{0.5\,\mathrm{s}}$ (mm/$^\circ$)$\downarrow$ & $H=16$ (mm/$^\circ$)$\downarrow$ & $H=50$ (mm/$^\circ$)$\downarrow$ & ROE (mm/$^\circ$)$\downarrow$ & PRCE (mm/$^\circ$)$\downarrow$ \\ \midrule

        \multicolumn{9}{l}{
            \textit{Normal: Robot-mounted
            (reference: Flexiv Rizon 4)}
        } \\

        Flexiv Rizon 4 (reference)
        & 99.4 & 1.0/5.9
        & Ref. & Ref.
        & Ref. & Ref.
        & \textbf{13.77}/2.03 & 14.48/1.46 \\

        Holistic Fusion~\cite{nubert2026holistic}
        & N/A & N/A
        & \textbf{4.68}/\textbf{0.27} & \textbf{0.98}/\textbf{0.09}
        & \textbf{1.92}/\textbf{0.13} & \textbf{4.07}/\textbf{0.26}
        & 13.86/2.10 & \textbf{11.45}/1.30 \\

        Insta360 X5 (offline vSLAM)$^{*}$
        & 59.8 & N/A
        & \underline{30.92}/1.44 & 4.35/0.41
        & \underline{11.49}/0.88 & \underline{28.51}/1.63
        & 21.30/\underline{2.92} & \underline{34.42}/1.56 \\

        RoboBaton Mini
        & \textbf{197.0} & 0.5/6.1
        & 22.45/\underline{2.20} & 4.46/\underline{0.71}
        & 8.83/\underline{1.32} & 18.17/\underline{2.41}
        & \underline{22.18}/2.31 & 22.15/\underline{2.15} \\

        iPhone 15 Pro
        & \underline{59.7} & \underline{41.0}/\underline{52.4}
        & 9.27/0.97 & 1.31/0.14
        & 3.13/0.36 & 7.65/0.89
        & 18.93/2.87 & 13.92/\textbf{1.13} \\

        Meta Quest 3S
        & 72.0 & 0.5/5.6
        & 19.11/1.94 & \underline{4.69}/0.30
        & 10.26/0.72 & 17.65/1.76
        & 16.72/\textbf{1.95} & 18.62/1.60 \\

        HTC VIVE Ultimate Tracker
        & 122.1 & \textbf{0.3}/\textbf{5.4}
        & 9.61/1.11 & 1.74/0.17
        & 3.61/0.41 & 8.13/1.02
        & 15.73/2.12 & 13.64/1.17 \\

        \midrule

        \multicolumn{9}{l}{
            \textit{Normal: Handheld
            (pseudo-reference: Holistic Fusion)}
        } \\

        Holistic Fusion (reference)$^{\dagger}$~\cite{nubert2026holistic}
        & N/A & N/A
        & Ref. & Ref.
        & Ref. & Ref.
        & -- & \textbf{23.45}/\textbf{1.74} \\

        Insta360 X5 (offline vSLAM)$^{*}$
        & 59.8 & N/A
        & 29.20/2.53 & 28.58/3.09
        & 39.76/3.57 & 28.12/2.93
        & -- & 40.28/3.43 \\

        RoboBaton Mini
        & \textbf{197.0} & \textbf{0.4}/3.9
        & \underline{79.50}/\underline{5.86} & \underline{79.83}/\underline{7.03}
        & \underline{112.30}/\underline{8.54} & \underline{78.55}/\underline{6.50}
        & -- & \underline{60.94}/\underline{4.91} \\

        iPhone 15 Pro
        &  \underline{59.7} & \underline{14.5}/\underline{44.3}
        & 28.05/1.98 & 27.53/2.32
        & 41.29/2.71 & 28.49/2.07
        & -- & 32.32/2.69 \\

        Meta Quest 3S
        & 72.0 & 0.5/1.3
        & 27.65/1.91 & 18.21/1.53
        & 34.72/2.47 & 23.03/1.96
        & -- & 29.57/2.35 \\

        HTC VIVE Ultimate Tracker
        & 122.8 & \textbf{0.4}/\textbf{1.2}
        & \textbf{14.03}/\textbf{0.97} & \textbf{11.21}/\textbf{0.86}
        & \textbf{18.20}/\textbf{1.29} & \textbf{12.79}/\textbf{1.20}
        & -- & 25.89/2.08 \\

        \bottomrule
    \end{tabular}}
\end{table*}

\begin{figure*}[!t]
\centering
\begin{minipage}[t]{0.634\linewidth}
    \vspace{0pt}
    \centering
    \includegraphics[width=\linewidth]{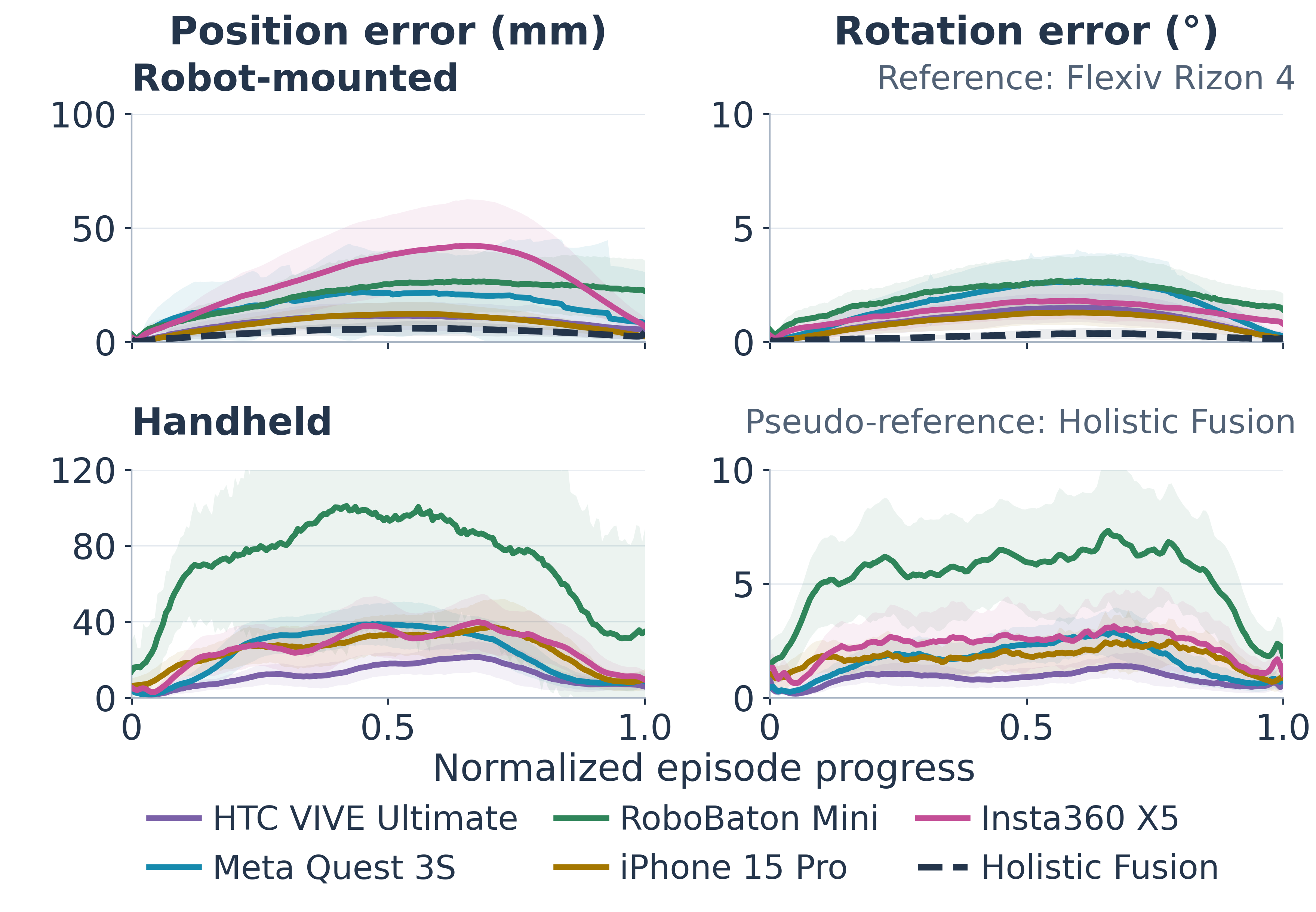}
    \caption{Visualization of trajectory noise in two hardware configurations.}
    \label{fig:trajectory-error-visualize}
\end{minipage}\hspace{0.01\linewidth}%
\begin{minipage}[t]{0.317\linewidth}
    \vspace{0pt}
    \centering
    \includegraphics[width=\linewidth]{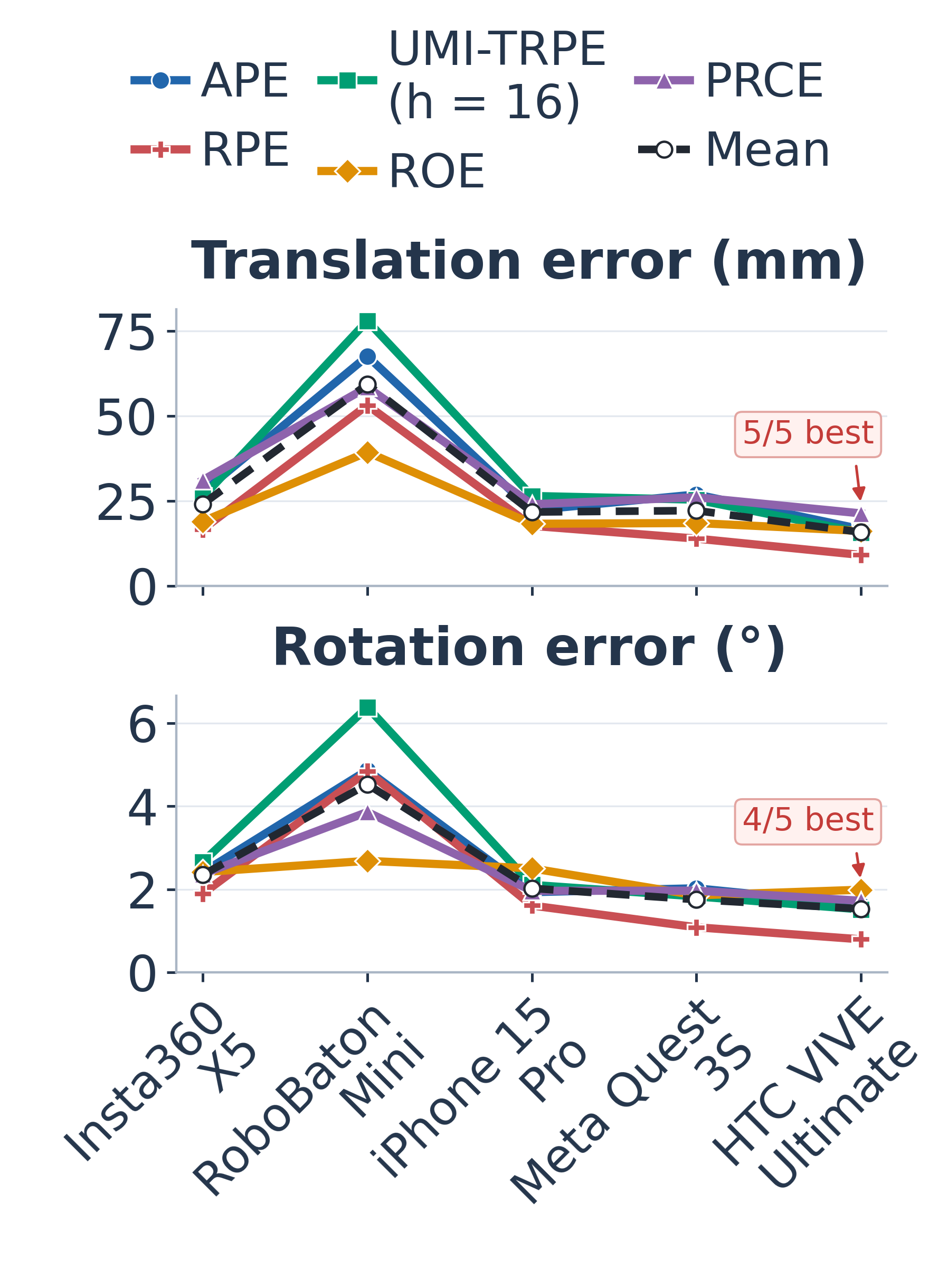}
    \caption{Tracker Comparison Results.}
    \label{fig:tracker-comparison.}
\end{minipage}
\end{figure*} 
For the handheld configuration, we construct pseudo-reference trajectories. We then identify tracker-specific error distributions relative to the reference and study their effects on policy performance.

\textbf{Trajectory Pseudo-Reference Construction.}
Following Holistic Fusion~\cite{nubert2026holistic}, we construct a pseudo-reference through offline factor-graph fusion of tracker poses and IMU measurements. Sensor rotation corrections and axis-wise noise scales are calibrated using robot-EEF trajectories and transferred to handheld recordings. With sensor extrinsics fixed, the optimizer estimates the body trajectory, velocity, IMU biases, and one map-to-world alignment per non-anchored tracker per episode. The internal coordinate anchor fixes the reference frame without being treated as ground truth.

\textbf{Absolute Pose Error Modeling.}
To ensure a fair comparison, we transform all trajectories into a reference coordinate system, synchronize timestamps, unify sampling intervals, and remove initial pose offsets. Specifically, we use the tracker with the lowest valid frame rate as the anchor and align and downsample the other trajectories accordingly. Adjacent frame indices are separated by the common physical sampling interval. We then compute the offset transformation matrices from the initial poses, using the Flexiv TCP as the reference for the Robot-EEF configuration and HTC for the handheld configuration.

After preprocessing, we compute the absolute pose error at each frame as $\mathbf{E}_i^{\mathrm{abs}}(t)=\mathbf{T}_i(t)^{-1}\mathbf{T}_r(t)$, which transforms the tracker pose to the reference pose. We apply the $\mathrm{SE}(3)$ logarithm to obtain six signed translational and rotational error coordinates. We fit a separate univariate distribution to each coordinate, yielding tracker-specific absolute pose error models relative to the reference.

\textbf{Frame-to-Frame Relative Pose Error Modeling.}
We then model frame-to-frame relative pose errors to characterize errors in tracker motion increments, which more closely reflect real tracker noise as illustrated in Figs.~\ref{fig:trajectory-error-visualize}. Let $\mathbf{T}(t)$ denote the pose at frame $t$. The transformation between consecutive poses is $\Delta\mathbf{T}(t)=\mathbf{T}(t)^{-1}\mathbf{T}(t+1)$. We compute the reference and tracker increments, $\Delta\mathbf{T}_r(t)$ and $\Delta\mathbf{T}_i(t)$, from temporally paired poses and define their discrepancy as $\mathbf{E}_i^\delta(t)=\Delta\mathbf{T}_r(t)^{-1}\Delta\mathbf{T}_i(t)$. We extract the translation and rotation-vector components from $\mathbf{E}_i^\delta(t)$ and fit a univariate distribution to each component across frames. Distribution parameters are estimated by maximum likelihood, and cross-validation selects the best-fitting distribution.

\textbf{Noise Sampling and Injection.}
In this subsection, we construct noise configurations from the identified tracker-specific distributions and inject sampled perturbations into demonstration actions. We quantify translational and rotational noise magnitudes relative to the reference and generate progressively scaled noise levels through axis-wise geometric interpolation:
$r_\alpha=r_{\mathrm{lo}}^{1-\alpha}r_{\mathrm{hi}}^\alpha$,
where $r_{\mathrm{lo}}$ and $r_{\mathrm{hi}}$ are the bounding absolute $95\%$ radii and $\alpha\in[0,1]$. To isolate the effects of translation and rotation, we also construct translation-only and rotation-only configurations.

We independently sample per-axis perturbations from the absolute pose noise and relative pose noise models. Let $\mathbf{T}(t)$ and $\mathbf{T}'(t)$ denote the original and perturbed demonstration poses, respectively. Absolute pose noise perturbs each pose as
$\mathbf{T}'(t)=\mathbf{T}(t)\mathbf{N}_{\mathrm{abs}}(t)^{-1}$,
where $\mathbf{N}_{\mathrm{abs}}(t)$ is constructed from sampled $\mathrm{SE}(3)$ logarithm coordinates. In contrast, relative pose noise perturbs the relative motion between consecutive frames. We first compute the original increment
$\Delta\mathbf{T}(t)=\mathbf{T}(t)^{-1}\mathbf{T}(t+1)$.
Let $\mathbf{N}_{\delta}(t)\in\mathrm{SE}(3)$ denote the sampled relative pose noise transform, with translation inserted directly and the sampled rotation vector converted to a rotation matrix. Starting from $\mathbf{T}'(s)=\mathbf{T}(s)$, the perturbed pose at the next frame is
\begin{equation}
\mathbf{T}'(t+1)
=
\mathbf{T}'(t)\bigl[\Delta\mathbf{T}(t)\mathbf{N}_{\delta}(t)\bigr].
\end{equation}
This noise accumulates across subsequent actions.

\subsection{Experimental Setup}
\label{subsec: exp-setup}

\begin{figure*}[!t]
\centering
\begin{minipage}[t]{0.66\textwidth}
\vspace{0pt}
\centering
\includegraphics[width=\linewidth]{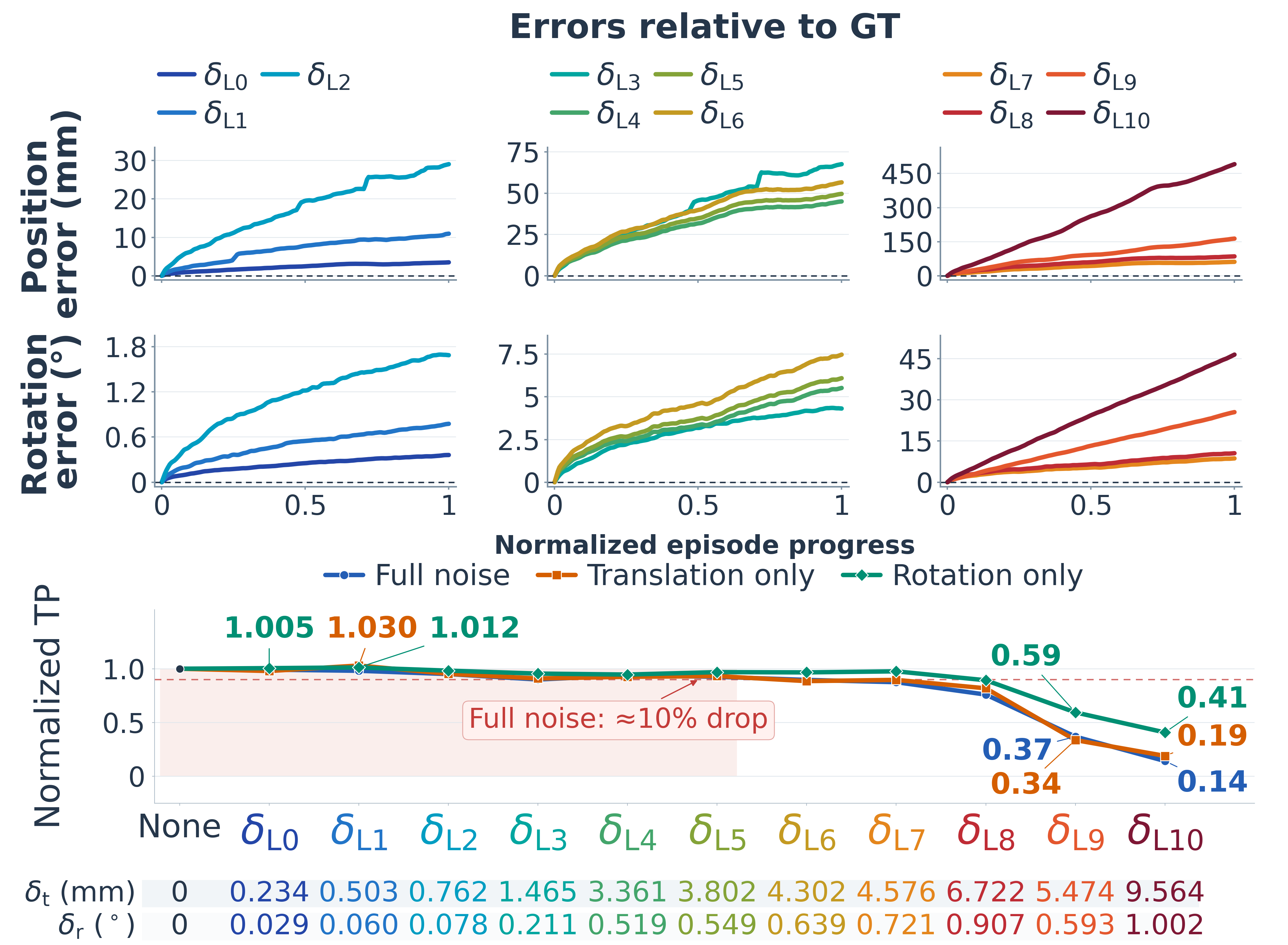}
\caption{Visualization of relative pose noise and experimental results under different noise configurations using RoboTwin data.}\label{fig:noise-pattern}
\end{minipage}
\hfill
\begin{minipage}[t]{0.33\textwidth}
\vspace{0pt}
\centering
\includegraphics[width=\linewidth]{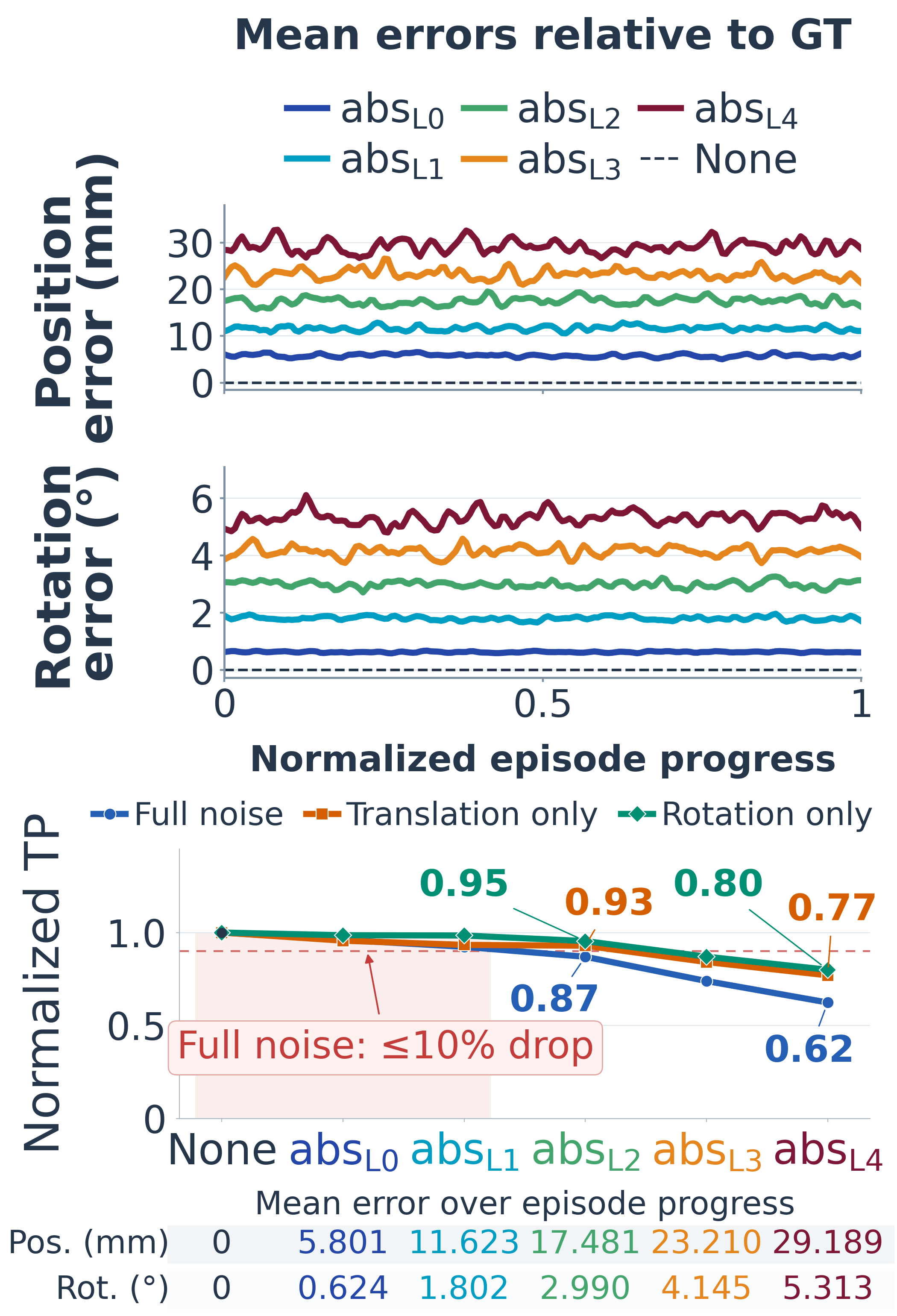}
\caption{Visualize same as Fig.~\ref{fig:noise-pattern}, but for absolute pose noise configuration.}
\label{fig:absolute_result}
\end{minipage}
\end{figure*}

\textbf{Policy Models and Training.}
We use Diffusion Policy~\cite{chi2025diffusion} for simulation and $\pi_{0.5}$~\cite{intelligence2025pi_} for real-world experiments. Diffusion Policy uses conditional denoising to model multimodal action distributions and generate temporally consistent action sequences. $\pi_{0.5}$ combines a PaliGemma backbone, comprising a SigLIP-So400m/14 vision encoder and a Gemma-2B language model, with a Transformer-based action expert. We train Diffusion Policy for 300 epochs and fine-tune $\pi_{0.5}$ for 50,000 steps. Following UMI~\cite{chi2024universal}, all policies predict relative end-effector poses.

\textbf{Policy Evaluation.}
Simulation policies are evaluated over 40 rollouts per task and configuration using 300 epochs checkpoints. Real-world policies are evaluated over 20 trials at different positions on the Flexiv Rizon 4 equipped with a Flexiv GN-01 gripper. We report \textbf{success rate (SR)} and \textbf{task progress (TP)} as defined in $\pi_{0.5}$~\cite{intelligence2025pi_}.For cross-task noise comparison, we define \textbf{normalized TP} as
\begin{equation}
\mathrm{NTP}_k = \frac{\mathrm{TP}_k}{\mathrm{TP}_k^{(0)}},
\end{equation}
where $\mathrm{TP}_k$ and $\mathrm{TP}_k^{(0)}$ are the mean progress scores for task $k$ under the evaluated and no-noise configurations, respectively, with the same data source and policy model.

\section{Experimental Analysis}

In this section, we analyze pose-tracker accuracy and the effects of relative pose noise and absolute pose noise on task performance. We then explore potential solutions by incorporating clean data through mixed and two-stage training to alleviate noise-induced performance degradation. 

\subsection{Trajectory Accuracy Evaluation}
We below investigate three questions: \textit{Does an oracle tracker with negligible noise relative to the robot reference exist? Do higher motion speeds increase tracking errors? Which tracker achieves the best overall trajectory accuracy?}

\begin{table*}[!t]
\centering
\caption{Task performance under different relative pose noise configurations using UMI and teleoperation data.}
\label{tab:precision_evaluation}
\scriptsize
\setlength{\tabcolsep}{2.5pt}
\renewcommand{\arraystretch}{0.95}
\resizebox{\linewidth}{!}{%
\begin{tabular}{l|cccccc|cc|cccc|cc|cc}
\toprule
\multirow{3}{*}{\shortstack[l]{Noise level\\
($\delta_{\mathrm{t}}$ [mm], $\delta_{\mathrm{r}}$ [$^\circ$])}}
& \multicolumn{8}{c|}{UMI Data}
& \multicolumn{6}{c|}{Teleoperation Data}
& \multicolumn{2}{c}{\multirow{2}{*}{Average}} \\
\cmidrule(lr){2-9}
\cmidrule(lr){10-15}
& \multicolumn{2}{c}{Moving Cup}
& \multicolumn{2}{c}{Stack Cups}
& \multicolumn{2}{c|}{Toss}
& \multicolumn{2}{c|}{Average}
& \multicolumn{2}{c}{Moving Cup}
& \multicolumn{2}{c|}{Stack Cups}
& \multicolumn{2}{c|}{Average}
& \multicolumn{2}{c}{} \\
\cmidrule(lr){2-3}
\cmidrule(lr){4-5}
\cmidrule(lr){6-7}
\cmidrule(lr){8-9}
\cmidrule(lr){10-11}
\cmidrule(lr){12-13}
\cmidrule(lr){14-15}
\cmidrule(lr){16-17}
& SR & TP
& SR & TP
& SR & TP
& SR & TP
& SR & TP
& SR & TP
& SR & TP
& SR & TP \\
\midrule
None $(0,\,0)$
& 11/20 & 70.0\%
& 1/20  & 70.0\%
& 10/20 & 82.2\%
& 36.67\% & 74.07\%
& 20/20 & 100.0\%
& 14/20 & 92.0\%
& 85.00\% & 96.00\%
& 56.00\% & 82.84\% \\
\midrule
$\delta_{\mathrm{L0}}$ $(0.234,\,0.029)$
& 9/20 & 67.5\%
& 3/20 & 73.5\%
& 10/20 & 82.5\%
& 36.67\% & 74.50\%
& 15/20 & 87.5\%
& 12/20 & 90.5\%
& 67.50\% & 89.00\%
& 49.00\% \textcolor{red}{($-7.00$)}
& 80.30\% \textcolor{green!50!black}{($-2.54$)} \\
$\delta_{\mathrm{L1}}$ $(0.503,\,0.060)$
& 7/20 & 62.5\%
& 2/20 & 77.3\%
& 12/20 & 81.3\%
& 35.00\% & 73.70\%
& 14/20 & 87.5\%
& 13/20 & 91.5\%
& 67.50\% & 89.50\%
& 48.00\% \textcolor{red}{($-8.00$)}
& 80.02\% \textcolor{green!50!black}{($-2.82$)} \\
$\delta_{\mathrm{L3}}$ $(1.465,\,0.211)$
& 6/20 & 52.5\%
& 3/20 & 66.5\%
& 8/20 & 71.3\%
& 28.33\% & 63.43\%
& 10/20 & 65.0\%
& 3/20 & 70.8\%
& 32.50\% & 67.90\%
& 30.00\% \textcolor{red}{($-26.00$)}
& 65.22\% \textcolor{green!50!black}{($-17.62$)} \\
$\delta_{\mathrm{L5}}$ $(3.802,\,0.549)$
& 5/20 & 47.5\%
& 2/20 & 63.5\%
& 9/20 & 77.5\%
& 26.67\% & 62.83\%
& 2/20 & 37.5\%
& 1/20 & 63.0\%
& 7.50\% & 50.25\%
& 19.00\% \textcolor{red}{($-37.00$)}
& 57.80\% \textcolor{green!50!black}{($-25.04$)} \\
$\delta_{\mathrm{L7}}$ $(4.576,\,0.721)$
& 3/20 & 50.0\%
& 1/20 & 60.5\%
& 11/20 & 76.3\%
& 25.00\% & 62.27\%
& 0/20 & 0\%
& 1/20 & 31.3\%
& 2.50\% & 15.65\%
& 16.00\% \textcolor{red}{($-40.00$)}
& 43.62\% \textcolor{green!50!black}{($-39.22$)} \\
$\delta_{\mathrm{L9}}$ $(5.474,\,0.593)$
& 1/20 & 52.5\%
& 0/20 & 7.5\%
& 0/20 & 43.8\%
& 1.67\% & 34.60\%
& 0/20 & 0\%
& 0/20 & 0\%
& 0.00\% & 0.00\%
& 1.00\% \textcolor{red}{($-55.00$)}
& 20.76\% \textcolor{green!50!black}{($-62.08$)} \\
\bottomrule
\end{tabular}%
}
\end{table*}

\begin{figure*}[!t]
\centering
\includegraphics[width=\linewidth]{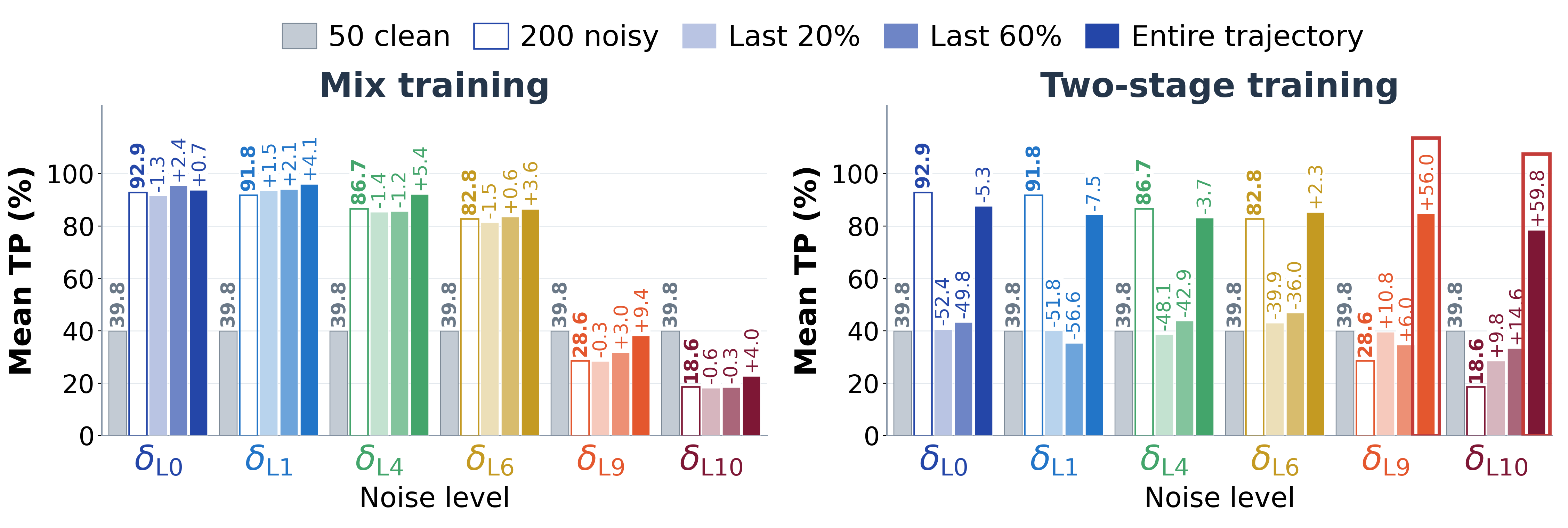}
\caption{RoboTwin results of incorporating unperturbed data into noise-perturbed data through mixed and two-stage training.}
\label{fig:mix-with-clean-data}
\end{figure*}

Table~\ref{tab:pose-tracker-normal-comparison} and Fig.~\ref{fig:trajectory-error-visualize} present full-trajectory comparisons for the robot-EEF and handheld configurations. All trackers provide approximately 60 Hz or higher acquisition rates, meeting basic data-collection requirements, while the iPhone exhibits the highest latency. In the robot-EEF configuration, the iPhone and HTC achieve APE values of approximately 10 mm and $1^\circ$, whereas RoboBaton Mini reaches approximately 80 mm and $6^\circ$ in the handheld configuration. Compared with robot-EEF recordings, handheld recordings exhibit approximately two to three times greater errors at higher motion speeds. Insta360 X5 shows relatively little change, potentially due to its offline SLAM processing. As shown in Fig.~\ref{fig:tracker-comparison.}, {\bfseries
\uline{HTC VIVE Ultimate Tracker achieves the lowest overall error relative to the robot reference}}.

\subsection{Effects of Noise on Task Performance}

We below investigate three questions: \textit{Do absolute pose noise and relative pose noise have similar effects on task performance? Does task performance decrease linearly with tracker error? Does noise affect task performance similarly when policies are trained on UMI and teleoperation data?}

Overall, Figs.~\ref{fig:noise-pattern} and~\ref{fig:absolute_result} show that {\bfseries
\uline{task performance decreases by less than 10\% when relative pose noise is below 4.5~mm in translation and $0.7^\circ$ in rotation, or absolute pose noise is below 17~mm and $3^\circ$, respectively}}. Specifically, we make three practical observations: \textbf{(1) Limited performance degradation under moderate noise.} At noise levels below $\delta_{\mathrm{L8}}$, the average normalized TP decreases by less than 15\% relative to the baseline, while the simulated mean cumulative errors reach up to approximately 70~mm and $9^\circ$, respectively. Mild noise can even improve performance in some configurations, as shown by the rotation-only result at $\delta_{\mathrm{L1}}$ in Fig.~\ref{fig:noise-pattern}. \textbf{(2) Nonlinear effects of noise on task performance.} Performance changes slowly at lower noise levels but declines sharply beyond a certain threshold. As relative pose noise increases from $\delta_{\mathrm{L8}}$ to $\delta_{\mathrm{L10}}$, the average normalized TP under the full-noise configuration drops to approximately 0.14, or 14\% of baseline. \textbf{(3) Similar performance trends under absolute pose noise and relative pose noise.} Consistent with the relative pose noise results, absolute pose noise causes less than a 10\% decrease in average normalized TP when the mean position and rotation errors reach approximately 11.6~mm and $1.8^\circ$, respectively. 

Table~\ref{tab:precision_evaluation} reports real-world performance trained on UMI and teleoperation data under different relative pose noise settings. Consistent with RoboTwin result, performance degradation mild under moderate noise. For UMI data, the decrease in average TP relative to the baseline is less than 15\% at noise levels below $\delta_{\mathrm{L5}}$, whereas on teleoperation data exhibit more pronounced degradation at lower noise levels, with a sharp decline beginning at $\delta_{\mathrm{L3}}$. This difference may be attributed to two factors: the UMI dataset is twice the size of teleoperation, improving robustness, and UMI data are collected in varied environments, improving generalization. Compared with RoboTwin, real-world is more sensitive to noise, which we attribute to the following reasons: (1) Real-world setting is under-observed, wrist-only rather than three views, and positional errors can cause occlusion of the objects. (2) Environmental variability makes fair evaluation more challenging. (3) Real-world training data are intuitively less uniformly distributed than simulated data.





\subsection{Training with Clean Data}

We investigate whether adding clean demonstrations mitigates noise-induced performance degradation. We compare mixed and two-stage training against 200 eposides noisy-only and 50 eposides clean-only baselines.

Fig.~\ref{fig:mix-with-clean-data} reveals that {\bfseries
\uline{highly noisy data are less effective than clean data and that two-stage training with a small clean data can substantially improve performance}}. Specifically, \textbf{(1)} Mixed training generally improves performance, but the gains are limited. \textbf{(2)} Two-stage training is effective at high noise levels, above $\delta_{\mathrm{L6}}$ in the right panel. The gains are more pronounced at higher noise levels, reaching 59.8 at $\delta_{\mathrm{L10}}$. \textbf{(3)} Partial trajectories improve performance only in certain cases: specific relative pose noise configurations and high absolute pose noise levels. \textbf{(4)} A large set of highly noisy trajectories is less useful than a small set of unperturbed demonstrations. At $\delta_{\mathrm{L9}}$ and $\delta_{\mathrm{L10}}$, training on 200 noisy episodes yields lowe than 50 unperturbed episodes.

\section{Limitations}

Despite our extensive evaluation of pose-tracker noise and its effects on policy learning, several limitations remain. \textbf{(1) Limited task and noise coverage.} Our experiments cover a limited range of tasks and noise levels, with restricted variation in task complexity and sensitivity to translational and rotational errors. \textbf{(2) Single-tracker UMI data collection.} We collect UMI demonstrations using only one tracker configuration; future work should include demonstrations collected with other trackers. \textbf{(3) Further exploration of mitigation strategies.} Although we propose two data-mixing strategies to mitigate noise-induced performance degradation, extending them to pretraining and investigating expert training in greater depth warrant further study to guide policy learning from diverse data sources.

\section{CONCLUSIONS}

In this paper, we extend the study of data quality to action noise, which overlooked in previous works. We first mount commonly adopted trackers on a robot-EEF and a handheld device and propose pose-tracker metrics for comprehensive comparison. We then investigate the effects of tracking noise on task performance and explore potential solutions to mitigate performance degradation. Extensive experiments show that task performance exhibits moderate tolerance to tracking noise but deteriorates sharply beyond a threshold, and that degradation caused by high noise levels can be mitigated with a small amount of clean teleoperation data.

\bibliographystyle{IEEEtran}
\bibliography{references}


\end{document}